\pdfoutput=1
\documentclass[letterpaper, 10 pt, conference]{ieeeconf}
\IEEEoverridecommandlockouts
\usepackage{amsmath,amssymb,mathrsfs,amsfonts,bm}
\usepackage{cite}
\usepackage{graphicx}
\usepackage{xcolor}
\usepackage{booktabs}
\DeclareMathAlphabet{\mathpzc}{OT1}{pzc}{m}{it}
\newcommand{\calb}{\mathpzc{b}}

\newcommand{\Ad}{\mathrm{Ad}}
\newcommand{\ad}{\mathrm{ad}}

\newcommand{\diag}{\mathrm{diag}}
\title{\LARGE \bf%
Targeted Identification of Spatially Varying Mechanical Parameters in Deformable Linear Objects}
\author{Andrea Gotelli, Tongjia Zheng, Jessica Burgner-Kahrs}

\newtheorem{proposition}{Proposition}

\newcommand{\K}{\mathcal{K}}
\newcommand{\M}{\mathcal{M}}
\newcommand{\D}{\mathcal{D}}

\newcommand{\Ka}{\mathcal{K}_{\mathrm{ang}}}
\newcommand{\Kl}{\mathcal{K}_{\mathrm{lin}}}
\newcommand{\Ma}{\mathcal{M}_{\mathrm{ang}}}
\newcommand{\Ml}{\mathcal{M}_{\mathrm{lin}}}
\newcommand{\Da}{\mathcal{D}_{\mathrm{ang}}}
\newcommand{\Dl}{\mathcal{D}_{\mathrm{lin}}}

\makeatletter\@ifundefined{IEEEproof}{\newenvironment{IEEEproof}{\proof}{\endproof}}{}\makeatother

\begin{document}

\maketitle
\thispagestyle{empty} %
\pagestyle{empty}

\begin{abstract}
Model-based manipulation and simulation of deformable linear objects (DLOs) require mechanical parameters that match the real object, yet these are rarely known and may vary along the arc-length.
Existing identification methods often rely on iterative model fitting and are limited to spatially uniform parameters or restricted deformation conditions.
We identify the arc-length-varying stiffness and mass distribution of a DLO, modeled as a geometrically exact Cosserat rod on $SE(3)$.
We construct parameter-selective virtual fields that analytically eliminate unwanted contributions, enabling sequential identification of mass and bending/torsional stiffness through linear least squares.
In simulation, these fields recover nonuniform profiles with median errors within $4.5\%$ under strong noise.
In experiments, the identified stiffness and rest curvature of a hose predict held-out shapes within about $1\%$ of its length, and the spatially varying mass profiles of two steel wires are recovered within {$7\%$}, on average.
\end{abstract}

\section{Introduction}
\label{sec:intro}

\begin{figure}[t]
    \centering
    \includegraphics[width=\linewidth]{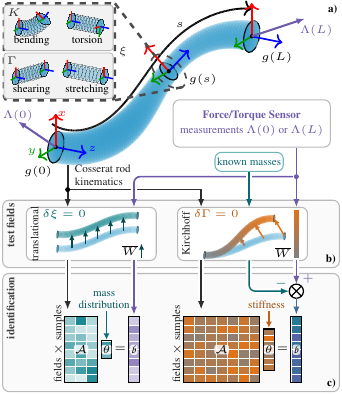}
    \caption{Graphical representation of the Cosserat rod theory a), the engineered test fields b) and the linear systems for identification c).}
    \label{fig:hook}
\end{figure}

The manipulation of deformable linear objects (DLOs), such as hoses, cables and thin wires, is receiving growing attention in robotics~\cite{Caporali2026}.
Model-based planning, control and sim-to-real transfer require stiffness and mass parameters that match the real object, yet these are rarely known and may vary along its length (Fig. \ref{fig:hook}-a).
Moreover, geometry and material properties enter the dynamics in combination. 
Some combinations barely affect the motion, yet bias the others if ignored.

DLO parameters are mostly identified by fitting a simulator or a learned surrogate to observed motion: differentiable simulators based on position-based dynamics~\cite{Liu2023} and discrete elastic rods~\cite{Chen2025} tune the stiffness by gradient descent on the shape mismatch, while learned models conditioned on physical parameters~\cite{Caporali2024} adapt them online.
Finite element models recover arc-length-varying stiffness and density, but only for planar beams~\cite{Lazorczyk2026}.
These problems are nonconvex, require repeated simulation and mostly return uniform parameters of a discretized or surrogate model.
Continuous rod models, mostly Cosserat rods, have been used to identify stiffness in soft actuators~\cite{Bartholdt2021} and wires~\cite{Mishani2022}, and stiffness and rest curvature in planar cables and rods~\cite{Zhao2025,Tiburzio2025}. 
However, all identify spatially uniform parameters, and~\cite{Zhao2025,Tiburzio2025} are restricted to planar deformations.
None identifies inertia: \cite{Bartholdt2021,Mishani2022,Zhao2025} rely on static or quasi-static models, and~\cite{Tiburzio2025} uses a measured mass.
The Virtual Fields Method (VFM)~\cite{Grediac2006,Pierron2012} offers an alternative, identifying stiffness and damping in beams and plates, including spatially varying properties~\cite{Giraudeau2005,Madinier2024}. 
By testing the principle of virtual work with chosen fields, VFM yields equations linear in the unknown parameters when the constitutive law permits. 
However, conventional VFM relies on full-field deformation measurements, whereas DLO manipulation typically provides sparse visual and boundary force/torque (F/T) measurements~\cite{Caporali2026}. 
Moreover, parameter-selective test fields are constructed from measured strains, making them sensitive to noise~\cite{Avril2004}.

With our work, we extend VFM to geometrically exact Cosserat rods on $SE(3)$~\cite{Antman1995}.
With this formulation, the test fields parameter selection is analytical and independent of data.
Identification follows from linear least squares, as in rigid robotics~\cite{Gautier1990}, with no simulation in the loop and no initial guess.
Our contributions are:
(i)~geometrically exact, parameter-selective test fields that isolate translational inertia and bending/torsional stiffness, substantially improving identification accuracy and robustness to measurement noise compared with generic test fields;
(ii)~a weak-form identification of the arc-length-varying parameters of a DLO from its measured kinematics and boundary wrenches;
(iii)~a validation in simulation and on three physical DLOs, with held-out hose shapes predicted and spatially varying mass profiles recovered.

\section{Cosserat Rod Mechanics}
\label{sec:setting}

We model a DLO as a Cosserat rod with arc-length $s\in[0,L]$ (Fig. \ref{fig:hook}-a).
Each cross-section has a pose $g(s,t)\in SE(3)$, with position $p$ and orientation $R$, where $t$ is time. The arguments $(s,t)$ are shown only when needed for clarity and are otherwise dropped.
We define $e_r\in\mathbb{R}^6$, $r=1, \ldots, 6$ as the canonical basis of $\mathbb{R}^6$.
The body-frame strain $\xi=(K^\top\;\Gamma^\top)^\top\in\mathbb{R}^6$ and velocity $\eta=(\Omega^\top\;V^\top)^\top\in\mathbb{R}^6$, with angular components first, satisfy
\begin{align}
&\frac{\partial g}{\partial s} =g_s=g\xi^{\wedge},\quad 
\frac{\partial g}{\partial t} =g_t=g\eta^{\wedge},\label{eq:derivatives}\\
&\xi_t=\eta_s+\ad_{\xi}\eta,\label{eq:kinematics}
\end{align}
with the map ${^\wedge} : \mathbb{R}^6 \mapsto se(3)$.
Here $K$ describes bending and torsion, and $\Gamma$ describes shear and stretch (Fig. \ref{fig:hook}-a).
The reference strain of a straight, unstretched rod is $\xi_0=(K_0^\top\;\Gamma_0^\top)^\top$, typically $K_0 = 0_3$, with $0_3 = (0\;0\;0)^\top$, and $\Gamma_0 = (0\;0\;1)^\top$.
The internal wrench $\Lambda=(C^\top\;N^\top)^\top$ contains the couple and force and follows the Kelvin--Voigt law:
\begin{equation}\label{eq:kv}
\Lambda= \K \epsilon+\D\xi_t,\quad \epsilon=\xi-\xi_0.
\end{equation}
For a symmetric cross-section whose centroid lies on the centerline, the stiffness $\K(s)$, the damping $\D(s)$ and the inertia per unit length $\M(s)$ are diagonal $6\times6$ matrices, with $\D$ structured as $\mu\K$:
\begin{equation}\label{eq:K-diag}
\begin{aligned}
    \K&=\diag\left(EI_x,\;EI_y,\;GJ,\;GS,\;GS,\;ES\right),\\
    \M&=\diag\left(\rho I_x,\;\rho I_y,\;\rho J,\;\rho S,\;\rho S,\;\rho S\right),
\end{aligned}
\end{equation}
where $E$ and $G$ are the Young and shear moduli, $\rho$ the density, $I_x$, $I_y$ the second moments of area, $J$ the torsion constant and $S$ the area.
Grouping the angular and linear parts we obtain: $\K=\diag(\Ka,\Kl)$ and $\M=\diag(\Ma,\Ml)$. %
With gravity as the only distributed external load, the balance is the partial differential equation (PDE):
\begin{equation}\label{eq:pde}
\M\eta_t-\ad_{\eta}^{T}\M\eta
=\Lambda_s-\ad_{\xi}^{T}\Lambda+\M F_G,
\end{equation}
where $F_G = \Ad_g^{-1}a_G$ with $a_G=(0_3^\top\; a_g^\top)^\top$ contains the gravity acceleration $a_g = -(0\;0\;9.81)^\top$.

\paragraph*{Identification problem}
We assume that only the length $L$ and gravity are known.
Measurements supply the boundary wrenches and sparse positions used to reconstruct the kinematics $g,\xi,\eta,\xi_t,\eta_t$.
The aim is to estimate the time-independent fields $\M(s)$, $\K(s)$ and the curvature at rest; the damping $\D(s)$ is kept in the derivation but not identified here.

\section{Parameter Identification}
\label{sec:identification}

To identify the PDE parameters of \eqref{eq:K-diag} we expand the unknowns in a functional basis and test the balance against a finite set of test fields, in its weak form.
The solution then follows from linear least squares.

\subsection{Parameter Basis}
\label{sec:basis}
We represent the unknown parameters in \eqref{eq:K-diag} using $B$ prescribed basis functions,
\begin{equation}\label{eq:basis}
    X(s)=\sum_{n=1}^{B}\diag(\theta_{X,n})\phi_n(s),\quad X\in\{\M,\K,\D\}.
\end{equation}
Here $\phi_n:[0,L]\to\mathbb{R}$ is a known scalar function and $\theta_{X,n}\in\mathbb{R}^{6}$ contains the unknown coefficients, for a total of $18B$.
The parameter vector $\theta\in\mathbb{R}^{18B}$ stacks the unknowns by block:
\begin{equation}\label{eq:theta}
    \theta=(\theta_{\Ka}^\top\;\theta_{\Kl}^\top\;\theta_{\Ma}^\top\;\theta_{\Ml}^\top\;\theta_{\Da}^\top\;\theta_{\Dl}^\top)^\top,
\end{equation}
where each block $\theta_k\in\mathbb{R}^{3B}$, $k\in\{\allowbreak\Ka,\allowbreak\Kl,\allowbreak\Ma,\allowbreak\Ml,\allowbreak\Da,\allowbreak\Dl\}$, collects, for $n=1,\dots,B$, the corresponding three angular or linear entries of $\theta_{X,n}$ in \eqref{eq:basis}.
Known equalities can be grouped~\cite{Khalil2002} (e.g. the $\rho S$ entries in $\M$), reducing the count of independent parameters.
We use Legendre polynomials mapped to $[0,L]$: the first is constant and the higher ones add spatial variation.
Increasing $B$ captures more complex spatial variations but also increases the number of parameters that must be identified from measurements.

\subsection{Weak-Form Identification}
Let $\mathcal{R}(s,t;\theta)\in\mathbb{R}^6$ be the left-hand side of \eqref{eq:pde} minus its right-hand side. Instead of enforcing $\mathcal{R}=0$ pointwise, we impose $\int_0^L W^T\mathcal{R}\,ds=0$ for chosen test fields $W:[0,L]\to\mathbb{R}^6$.
A test field acts as a spatial probe: its direction selects force or moment components, and its magnitude and sign determine how different regions contribute.
Using \eqref{eq:kv} in \eqref{eq:pde}, multiplying by $W^T$ and integrating by parts gives:
\begin{equation}\label{eq:master}
\begin{aligned}
\int_0^L \big[&W^T\big(\M\eta_t-\ad_{\eta}^{T}\M\eta-\M\Ad_g^{-1}a_G\big)\\
&+\delta\xi ^T(\K\epsilon+\D\xi_t)\big]ds
=[W^T\Lambda]_0^L,
\end{aligned}
\end{equation}
where $W$ is continuous and piecewise $C^1$, and
\begin{equation}\label{eq:covariant}
\delta\xi=W_s+\ad_{\xi}W
\end{equation}
is the strain variation induced by the virtual twist $W$ (in the same way that $\eta$ induces $\xi_t$ in \eqref{eq:kinematics}).
This formulation has three benefits.
First, \emph{integration by parts avoids spatial differentiation of the internal wrench}, reducing sensitivity to noise in the reconstructed kinematics.
Second, \emph{the choice of the test field determines which boundary wrenches must be measured}: a field that vanishes at one end requires a single F/T sensor.
Finally, \emph{the test fields select which projections of the balance enter the identification}, allowing for targeted and better conditioned identification \cite{Ayusawa2014}.

\subsection{Linear System and Least Squares Solution}
\label{sec:least-squares}
Substituting \eqref{eq:basis} into \eqref{eq:master} gives one linear equation per test field and time sample,
\begin{equation}\begin{aligned}
    &A(t)\theta=b(t), \qquad b=[W^T\Lambda(t)]_0^L \label{eq:Atheta=b}\\
    &A=[A_{\Ka}\;A_{\Kl}\;A_{\Ma}\;A_{\Ml}\;A_{\Da}\;A_{\Dl}],
\end{aligned}\end{equation}
where each column of $A$ is the integral in \eqref{eq:master} of one basis function, and $b$ is the boundary term.
Stacking the $T$ samples of a trajectory gives $\mathcal{A}\theta=\calb$ (Fig. \ref{fig:hook}-c).
The columns are scaled to unit norm, since the coefficients span several orders of magnitude, and
\begin{equation}\label{eq:ls}
\hat\theta=\arg\min_{\theta}\|\mathcal{A}\theta-\calb\|_2^2
\end{equation}
is solved by QR factorization, then unscaled.

This system holds for any admissible test fields, but their choice determines which parameter blocks enter $\mathcal{A}$ and which boundary wrenches enter $\calb$.

\section{Test Field Families}
\label{sec:test-families}
We first present generic fields, the usual choice in VFM, which retain all parameter blocks and serve as a baseline.
We then derive two engineered families that eliminate unwanted contributions: translational fields, which isolate the mass distribution, and Kirchhoff fields, which identify bending and torsional stiffness.

\subsection{Generic test fields}
The usual choice in VFM multiplies a scalar shape by a unit vector, $W=\psi(s)\,e_r$, so that $\delta \xi=(\psi_s+\psi\,\ad_{\xi})e_r$, with polynomials or cosines for the identification of varying properties~\cite{Pierron2012}.
We take the cosines:
\begin{equation}
    \psi_m(s)=\cos\!\left(\frac{(m-1)\pi s}{L}\right), \quad m=1,\dots,Q
\end{equation}
with $Q$ shapes, whose first member is the constant field $W\equiv e_r$.
These fields involve every entry of $\M$, $\K$ and $\D$, and, since the cosines are nonzero at both ends, they require the wrench at both ends.

\subsection{Engineered test fields}

The key to targeted identification lies in the virtual strain $\delta\xi$ in \eqref{eq:master}: each term of stiffness and damping contributes only through the corresponding component of $\delta\xi$.
Setting selected components to zero eliminates the unwanted parameters.
In the Cosserat framework, these virtual strains correspond to kinematically compatible virtual motions, which we construct using world-frame test fields.

\begin{proposition}\label{prop:world-fields}
Let $\overline{W}:[0,L]\to\mathbb{R}^6$ be a $C^1$ virtual twist expressed in the world frame, and $W=\Ad_g^{-1}\overline{W}$ its expression in the body frame. Then its virtual strain is:
\begin{equation}\label{eq:covariant-ansatz}
    \delta\xi=\Ad_g^{-1}\overline{W}_s .
\end{equation}
\end{proposition}
\begin{IEEEproof}
Since $g_s=g\,\xi^{\wedge}$, the adjoint map varies along the rod as $\frac{d}{ds}\Ad_g^{-1}=-\ad_{\xi}\Ad_g^{-1}$.
By the product rule: $W_s=-\ad_{\xi}W+\Ad_g^{-1}\overline{W}_s$, and the term $\ad_{\xi}W$ cancels in \eqref{eq:covariant}.
\end{IEEEproof}

Proposition~\ref{prop:world-fields} allows us to prescribe the virtual strain through the spatial derivative of a world-frame test field while preserving kinematic compatibility. 
We exploit this property to construct two parameter-selective field families.

\subsubsection{Translational fields}
A constant $\overline{W}=e_r$ induces $\delta \xi = 0_6$: a rigid virtual motion (Fig. \ref{fig:hook}-b).
This eliminates all stiffness and damping contributions from \eqref{eq:master}, leaving the Newton--Euler balance of the rod, the continuum analogue of base-link inertial identification~\cite{Ayusawa2014}. 
Choosing translation, $r=4,5,6$, further isolates the linear mass density $\rho S$ in \eqref{eq:K-diag}.

\subsubsection{Kirchhoff fields}
The virtual strain $\delta \xi=\psi_m\,e_r$, with $r=1,2,3$, retains only bending and torsional stiffness.
By Proposition~\ref{prop:world-fields}, it is obtained with $\overline{W}_s=\psi_m\,\Ad_g e_r$.
Writing $e_r=(u_r^\top\;0_3^\top)^\top$, with $u_r\in\mathbb{R}^3$ the $r$-th unit vector, this is:
\begin{equation}
\overline{W}_s=\psi_m\begin{pmatrix}R\,u_r\\ p\times(R\,u_r)\end{pmatrix},\qquad \overline{W}(0)=0 ,
\end{equation}
a virtual rotation about the axis $R\,u_r$ through $p(s)$, the Kirchhoff kinematics in which cross-sections tilt but do not slide (Fig. \ref{fig:hook}-b).
The field $\overline{W}$ is obtained by integration; its initial condition makes only the tip wrench measurement needed.
These fields retain inertial contributions, supplied using known or previously identified mass parameters.

Together, these engineered fields enable sequential identification: translational fields isolate the mass distribution, while Kirchhoff fields identify bending and torsional stiffnesses. %

\section{Numerical Simulations}
\label{sec:numerical-verification}
We evaluate, in simulation, the accuracy and noise sensitivity of the proposed identification method by comparing engineered and generic test fields for recovering spatially varying stiffness and mass distribution.

\subsection{Simulation Setup}
\label{sec:sim-setup}

\subsubsection{DLO}
We simulate \eqref{eq:pde} with the Shooting formulation~\cite{Till2019}, at $30$\,Hz with the implicit BDF-$\alpha$, with $\alpha=-0.48$ and $33$ equidistant nodes along $s$. %
The outputs are the DLO kinematics at each node and the boundary wrenches, both at each time step.
The DLO is clamped at $s=0$ and hangs under gravity, with $L=0.6$\,m, $EI=3.22\times10^{-2}$\,N\,m$^2$, $GJ=2.42\times10^{-2}$\,N\,m$^2$ and $\rho S=3.17\times10^{-2}$\,kg\,m$^{-1}$.
Every entry of $\K$ varies as $1+0.35\sin(\pi s/L)$, except $EI_y$, which varies as $1+0.35\cos(\pi s/L)$, and $\M$ varies as $1+0.60\cos(\pi s/2L)$ (true profiles in Fig.~\ref{fig:sim-profiles}). %
The damping term $\mu=10^{-4}$\,s is not identified. 

\subsubsection{Parameter Basis}\label{sec:parameter-basis-simu}
The profiles above are sinusoidal, but the identification represents them with the $B=5$ Legendre polynomials $\phi_n$ of Section~\ref{sec:basis}.
The reference coefficients $\theta^\star$ can be obtained by least-squares fit of $\K$ and $\M$ at the simulation nodes, with the resulting profiles lying within $0.35\,\%$ of the true ones ($0.1\,\%$ in median).
The three linear entries of $\M$ are equal and are combined into a single coefficient $\rho S$, so that $\Ml$ has $B=5$ unknowns.

\subsubsection{Motions}
We simulate two motions: 
the dynamic \textit{swing}, where the mid-point is pulled before being released, exciting the inertial parameters needed to recover the mass distribution; and the (quasi-static) \textit{circle}, with the DLO tip pulled in a circular trajectory, providing deformation data for stiffness identification.

\begin{figure}[t]
\centering
\includegraphics{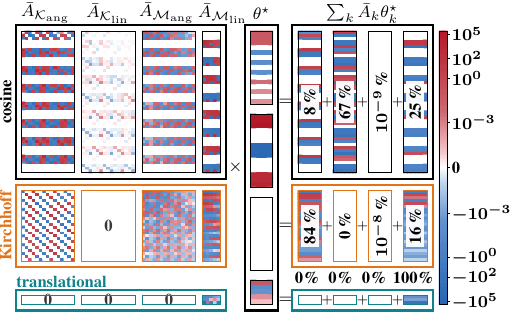}%
\caption{Composition of the linear system \eqref{eq:Atheta=b} on the \emph{circle} motion (exact data) for the cosine (black), Kirchhoff (orange) and translational (teal) test fields, with $Q=8$ and $B=5$; damping is left out.
\emph{Left:} the time-summed column blocks $\bar{A}_k=\sum_t A_k(t)$, $k\in\{\Ka,\Kl,\Ma,\Ml\}$; one row per test field ($48$, $24$ and $3$) and one column per coefficient ($3B=15$ per block, and $B=5$ for $\Ml$, whose entries are merged into $\rho S$).
\emph{Center:} the reference coefficients $\theta_k^\star$, the Legendre coefficients of the true profiles.
\emph{Right:} the products $\bar{A}_k\theta_k^\star$, each labelled with its share $\|\bar{A}_k\theta_k^\star\|/\sum_j\|\bar{A}_j\theta_j^\star\|$ in \%.
All values share one symmetric logarithmic color scale (bar on the right): white is exactly zero, and blocks that vanish identically are marked $0$.}
\label{fig:columns-groups}
\end{figure}

\subsubsection{Noise}
We test how errors in the inputs of the identification affect each family of test fields.
We add independent white Gaussian noise, over $10$ draws, to the simulated states and wrenches: $1$\,mm and $1^\circ$ on $g$ (these errors differenced over an assumed marker spacing of $0.12$\,m for $\xi$), $5\%$ of the rms of each component on $\eta$, $\xi_t$ and $\eta_t$, and $10$\,mN and $0.1$\,mN\,m on the wrenches, above the noise of our sensor.
The states are not reconstructed from the noisy poses; their errors are drawn independently, without the correlations that fitting and filtering would introduce.
This sensitivity test therefore isolates the identification, while the experiments (Section~\ref{sec:experiments}) test the full sensing pipeline. 

\subsection{Comparison of Test Fields}
\label{sec:ablation}

We compare three strategies on the same data and basis, using $Q=8$ cosine shapes; damping is not identified.

\noindent
\emph{(a) Generic fields, all blocks.}
Since these fields cannot separate $\M$ from $\K$, we stack the swing and the circle in one system.
The $6Q=48$ fields use the wrenches at both ends to identify $50$ unknowns: $B=5$ for $\rho S$ and $3B=15$ for each of $\Ma$, $\Ka$ and $\Kl$.

\noindent
\emph{(b) Generic fields, reduced.}
As (a), but we omit $\Ma$ and $\Kl$, leaving $20$ unknowns.
Their values are unknown, so their contributions cannot be moved to $b$.

\noindent
\emph{(c) Engineered fields (ours).}
We identify the same $20$ unknowns in two stages.
First, the three translational fields give $\rho S$ from the swing, using the wrenches at both ends; the swing is needed because, with these fields, quasi-static data only give the total mass.
Second, the $3Q=24$ Kirchhoff fields give $\Ka$ from the circle, using only the tip wrench.
With the coefficients $\hat\theta_{\Ml}$ from the first stage moved to the right-hand side:
\begin{equation}\label{eq:stage-stiffness}
    A_{\Ka}\theta_{\Ka}=b-b_{\Ml}, \quad b_{\Ml}=A_{\Ml}\hat\theta_{\Ml}.
\end{equation}

\begin{table}[t]
\centering
\caption{Test fields (cosine $Q=8$) compared on the same simulated motions: median relative error along $s$ (\%), over $10$ noise draws on noisy data.}
\label{tab:ablation}
\setlength{\tabcolsep}{4pt}
\begin{tabular}{l | rrrr | rrrr}
\toprule
 & \multicolumn{4}{c|}{Exact data} & \multicolumn{4}{c}{Noisy data} \\
Test fields   & $EI_x$ & $EI_y$ & $GJ$ & $\rho S$ & $EI_x$ & $EI_y$ & $GJ$ & $\rho S$ \\
\midrule
(a) baseline  & {0.23} & {0.35} & {0.23} & {1.47} & {60.7} & {26.2} & {76.7} & {132} \\
(b) reduced  & {2.76} & {7.43} & {2.39} & {132} & {56.2} & {26.2} & {69.9} & {133} \\
(c) \textbf{(ours)}  & {\textbf{0.03}} & {\textbf{0.09}} & {\textbf{0.01}} & {\textbf{0.35}} & {\textbf{2.61}} & {\textbf{1.11}} & {\textbf{4.47}} & {\textbf{1.31}} \\
\bottomrule
\end{tabular}
\end{table}

\begin{figure}[t]
\centering
\includegraphics{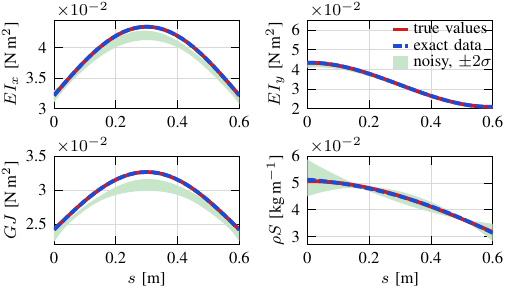}%
\caption{Profiles identified by the engineered fields on exact data and on noisy data ($\pm2\sigma$ band of $10$ noise draws).}
\label{fig:sim-profiles}
\end{figure}

\subsubsection{Composition of the linear system}
Fig.~\ref{fig:columns-groups} splits the time-summed system \eqref{eq:Atheta=b} on the \textit{circle}, for each field family.
The main takeaway is how the kinematics (contained in $\bar{A}$) couple with the physical parameters (contained in $\theta^\star$).
With the cosine fields, even if $\bar{A}_{\Kl}$ carries little kinematic information (infinitesimal shear and stretch), it multiplies $\theta_{\Kl}^\star$ (of order $10^{5}$\,N), so that $\bar{A}_{\Kl}\theta^\star_{\Kl}$ makes up $67\,\%$ of the total contribution of the four blocks.
Keeping it requires full-field measurements; removing it, as in (b), leaves this term unexplained, and least squares assigns it to the other unknowns.
The Kirchhoff fields leave $\Ka$ ($84\,\%$) and $\Ml$ ($16\,\%$), and the translational fields keep only $\Ml$.
Under every family, $\Ma$ contributes less than $10^{-7}\,\%$, which is why it is not identified in (b) and (c).

\begin{figure}[t]
\centering
\includegraphics[width=.8\linewidth]{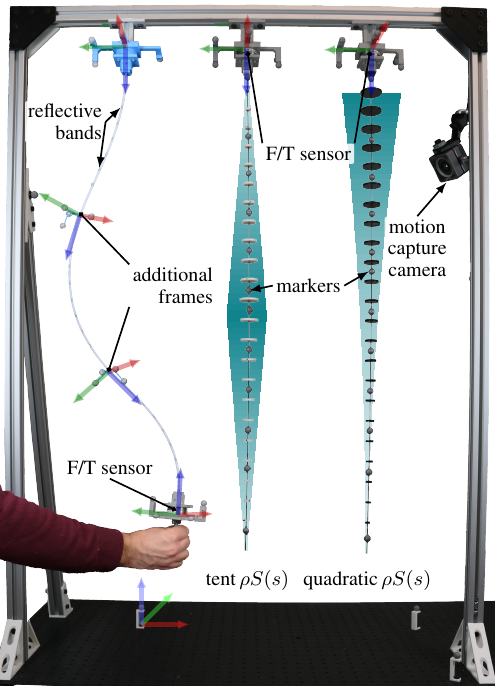}
\caption{Experimental setup with the 3 DLOs: the PA12 hose (left) and the steel wires with tent (center) and quadratic (right) profiles, highlighted.}
\label{fig:setup}
\end{figure}
\subsubsection{Results on exact data}
Table~\ref{tab:ablation} reports the errors of the three strategies.
Strategy (a) is accurate, with median errors of $0.2$--$1.5\%$.
Removing the two blocks in (b) biases every parameter: the errors rise to $2.4$--$7.4\%$ on the stiffness and $132\%$ on $\rho S$.
Our approach (c) is the most accurate. On the stiffness it is within $0.1\%$, the best achievable with this basis (Section~\ref{sec:parameter-basis-simu}); on $\rho S$ it is within $0.35\%$ (Fig.~\ref{fig:sim-profiles}).

\subsubsection{Results on noisy data}
With noise, (a) and (b) both fail, with errors of $26$--$77\%$ on the stiffness and about $132\%$ on $\rho S$.
In (a), the noise on shear and stretch also enters through the columns of $\Kl$, where the large shear and axial stiffness amplifies its effect.
Our approach (c) remains within $1.1$--$4.5\%$ on the stiffness and $1.3\%$ on $\rho S$.
Its $\pm2\sigma$ band in Fig.~\ref{fig:sim-profiles} reaches $4\%$ of the peak on the stiffness and $14\%$ on $\rho S$ near the clamp, where the rod barely moves, which reduces the information carried by the data.

\section{Experimental Validation}
\label{sec:experiments}

We experimentally validate the proposed identification framework on three DLOs: a curved hose to evaluate stiffness and rest-curvature identification, and two steel wires with prescribed nonuniform mass distributions to assess spatial parameter recovery. 
The recorded motions are shown in the supplementary video.

\subsection{Setup and Processing}
\label{sec:exp-setup}

\paragraph{Instruments}
An ATI Mini40 F/T sensor (calibration SI-40-2), sampled at $1$\,kHz by a National Instruments USB-6210 board, holds one end of the object through a 3D-printed clamp.
An OptiTrack system (7 cameras, with Motive~3.4) tracks, at about $240$\,Hz, the reflective markers along the object and the rigid-body frames (Fig. \ref{fig:setup}).
Both streams are time-stamped by the same clock.
The mass and the center of mass of the clamp, identified beforehand, are removed from the readings, and the wrench is moved to the edge of the DLO.

\paragraph{Kinematics}
The markers are labelled from the clamp as a chain of nearest neighbors and followed by continuity.
Every signal is filtered by a fourth-order zero-phase Butterworth filter at $20$\,Hz for swinging wires, $5$\,Hz for the manipulated hose, and resampled at $100$\,Hz.
To reconstruct the kinematics along the DLO at every sample, we use the Geometric Variable Strain (GVS) framework for its numerical stability~\cite{Boyer2021}.
The GVS is used as a curve-fitting method, defining a set of shape coordinates (coefficients of Legendre polynomials, in this case) fitted by nonlinear least squares on the markers and rigid body poses.
The shape coordinates are filtered once more and differentiated by five-point central differences, which gives $g$, $\xi$, $\eta$ and $\eta_t$.

\subsection{Stiffness and Rest Curvature of a Hose}
\label{sec:exp-dlo}

\begin{table}[t]
    \centering
    \caption{Stiffness and rest curvature of the PA12 hose: identified from one manipulation (ours), and characterized on static data.}
\label{tab:exp-dlo}
\setlength{\tabcolsep}{2.4pt}
    \begin{tabular}{l l c c c c}\toprule
  & & $EI$ & $GJ$ & $(K_{0, x}, \,K_{0, y})$ & $|K_0|$  \\
 Method & Data & \multicolumn{2}{c}{($10^{-3}$\,N\,m$^2$)} & (m$^{-1}$) & (m$^{-1}$) \\\midrule
Plane fit & rest shapes      & --     & --     & --                & $4.87\pm0.13$   \\
GVS & 8 hangs        & $3.61$ & $2.47$ & $(-0.94,\,5.07)$  & $5.16$  \\
Shooting & 8 hangs   & $4.17$ & $2.28$ & $(-0.99,\,4.90)$  & $5.00$  \\
\textbf{(ours)} & \textbf{manipulation}          & $4.53$ & $3.32$ & $(\phantom{-}0.17,\,5.05)$   & $5.05$  \\\bottomrule
\end{tabular}
\end{table}

\begin{figure}[t]
\centering
\includegraphics{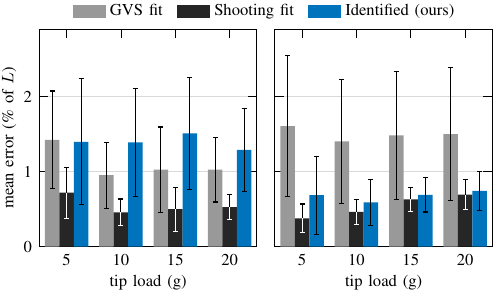}%
\caption{Mean error, with its standard deviation over the bands, of the static shapes of the eight loaded hangs, with gravity in the plane of the hose rest curvature (left) or perpendicular to it (right), for the three parameter sets of Table~\ref{tab:exp-dlo} used in a Shooting simulation, fed with the known tip loads.}
\label{fig:exp-dlo-errors}
\end{figure}

For this experiment, we assume spatially uniform stiffness and rest curvature to evaluate the identification accuracy independently of spatial parameterization.

\paragraph{Object and motion}
The DLO is a PA12 hose of inner/outer diameters of $2$ and $4$\,mm, curved at rest, $902.5$\,mm long between the clamps and weighing $10.34$\,g.
Its shape is tracked by $23$ bands of reflective tape and by two frames (weighing $m_f = 1.6$\,g each) (Fig. \ref{fig:setup}).
The frames have been added to help the kinematics reconstruction, specifically providing information about the torsional twist.
While the base is fixed, the F/T sensor is attached to the tip and moved, by the operator, along wide circles, tilting it up to about $100^\circ$.
The shape is fitted with four Legendre modes per curvature and three for the twist.

\paragraph{Identification}
For recovering the stiffness, we use the Kirchhoff fields ($Q=8$).
$EI_x$ and $EI_y$ are lumped in a single parameter $EI$. %
The rest strain $\xi_0$ is a curvature $K_0=(K_{0,x}\;K_{0,y}\;0)^\top$, without torsion.
Since the two frames apply localized masses, using the translational fields would give an approximate distribution of the mass.
Instead, we show that known parameters can be added to \eqref{eq:Atheta=b} as:
\begin{equation}\label{eq:known-mass}
    A_{\Ka}\theta_{\Ka}= b - b_{\Ml} + \sum_i W(s_i)^T M_f\,F_G(s_i),
\end{equation}
where $M_f=m_f\,\diag(0_3,I_3)$ is the mass of the frame at $s_i$ and $b_{\Ml}= A_{\Ml} \theta_{\Ml}$, from the mass density measured on a scale.
To identify $K_0$, $EI$ and $q=EI\,K_0$ are solved together, and give $K_0=q/EI$ componentwise.

\paragraph{Results}
To test these parameters, we recorded the hose in static hangs under tip loads of $5$--$20$\,g, clamped with its plane of rest curvature either containing gravity or perpendicular to it, which induces twist, for a total of 8 hangs.
We compare with two fits of the stiffness and rest curvature on these hangs: the Shooting method, minimizing the shape error of a static Cosserat rod with MATLAB \texttt{fminsearch}, which encompasses the optimization-based identification from static equilibria~\cite{Bartholdt2021}; and a GVS fit, in the fashion of~\cite{Tiburzio2025} (Table~\ref{tab:exp-dlo}).
For consistency, all the parameters are then used in a Shooting simulation fed with the known tip load, and compared with the recorded shapes.
Identified from a separate manipulation, our parameters predict the eight hangs within $1.04\%$ of the free length on average ($2.6\%$ at worst), against $1.30\%$ for the GVS fit and $0.54\%$ for the Shooting fit, both optimized on these same hangs (Fig.~\ref{fig:exp-dlo-errors}).
Identifying $EI_x$ and $EI_y$ separately changes the mean shape error of every method by at most $0.13\%$ of $L$.
The identified $GJ/EI = 0.73$ is close to the $0.71$ of an isotropic tube ($\nu=0.4$).
An independent estimate of $|K_0|$ is obtained by fitting a circle to the hose at rest on a plane (Table~\ref{tab:exp-dlo}).
The three estimates are within $3$--$6\%$ of it, ours at $5.05$\,m$^{-1}$ ($+3.7\%$).
The estimates of $EI$ differ by up to $25\%$ but lie in the same valley of the hang error, which stays within $2\%$ of $L$ for $EI\in[3.6,5.3]\times10^{-3}$\,N\,m$^2$ and $|K_0|\in[4.3,5.6]$\,m$^{-1}$: static shapes determine $EI$ only to about $\pm25\%$.
Moreover, our approach accounts directly for the localized frame masses, whereas each simulation must break the numerical integration to add the localized wrench.

\subsection{Mass Distribution of Two Steel Wires}
\label{sec:exp-rods}

\begin{figure}[t]
\centering
\includegraphics{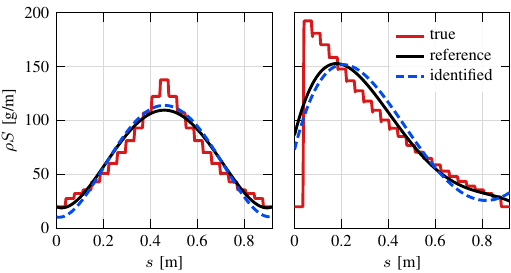}%
\caption{Mass per unit length of the tent (left) and quadratic (right) wires along $s$.}
\label{fig:exp-mass}
\end{figure}

\paragraph{Objects}
We use two oil-tempered spring-steel wires (ASTM A229) of diameter $1.6$\,mm and length $L=896$\,mm, carrying $12$ spherical markers (diameter $12$\,mm, $0.316$\,g each) and $23$ 3D-printed disks, $4$\,mm thick, equispaced with a pitch of $d = 36.6$\,mm (see Fig. \ref{fig:setup}).
These disks are organized in two sets giving a \emph{tent} profile, from $0.28$\,g at both ends to $4.30$\,g at the center, and a \emph{quadratic} profile, from $6.30$\,g at $s=d$ to $0.34$\,g at $s = L - d$, for a total of $59.31$ and $80.76$\,g.
We can compute the ground truth mass profile by moving average of the wire and disks mass along the arc-length.

\paragraph{Motion}
The FT sensor is mounted on the fixed support and holds one end of the wire, which hangs from it (Fig. \ref{fig:setup}).
The operator pulls the wire by hand, releases it, and lets it swing freely for $30$\,s.
Only the free swing is used, from $0.3$\,s after the release, which is detected as the sharpest change of the base force.
Since properties near the base are poorly identified due to a lack of excitation (Section \ref{sec:ablation}), the wires have been attached both at $s=0$ (end A) and $s=L$ (end B), and pulled from the tip, for two recordings per wire.

\paragraph{Identification}
To represent the mass per unit length, we use $B=5$ Bernstein polynomials (degree $4$), which are nonnegative, so that $\theta\geq0$ ensures $\rho S\geq0$.
The system \eqref{eq:ls} is solved under the constraint $\theta\geq0$ (MATLAB \texttt{lsqnonneg}).
For each wire, the two recordings (clamped by ends A and B) are stacked in one regression.

\paragraph{Results}
By the nonnegative least-squares fit of the Bernstein polynomials on the true mass profile, we obtain a reference mass distribution which can be used as a fair comparison for the identified profiles.
The total masses identified from the stacked takes are $59.02$ and $80.94$\,g ($-0.5\%$ and $+0.2\%$).
Averaged along the wire, the profiles deviate from the reference by $3.7$\,g\,m$^{-1}$ on the tent wire and $6.0$\,g\,m$^{-1}$ on the quadratic one, $5.7\%$ and $6.7\%$ of their mean (Fig.~\ref{fig:exp-mass}).

\section{Conclusion}

We introduced targeted identification of spatially varying stiffness and mass density in Deformable Linear Object (DLO).
With the geometrically exact Cosserat rod theory, we engineered test fields for exact parameter selection, with solution obtained by least squares.
The identification relies on a linear Kelvin–Voigt constitutive law, with damping excluded from the actual identification.

We evaluated the performances in simulation, while experiments validate the proposed identification framework on three DLOs: a curved PA12 hose and two steel wires with prescribed nonuniform mass distributions.
These provide convincing validation for elastic rod-like objects, but not necessarily for the broader range of flexible cables, ropes, and soft tubing encountered in robotic manipulation.
The experiments do not establish whether the method remains accurate for highly compliant DLOs exhibiting nonlinear elasticity, substantial viscoelasticity, or hysteresis.
Finally, the approach is data intensive: the kinematics is obtained offline, fit on markers distributed along the DLOs.

Future work should address the aforementioned limitations.
First by extending identification to nonlinear and rate-dependent material behavior.
Then, state estimation approaches could be coupled with identification to reduce the reliance on visual markers.
Finally, the parameter identification could be improved by designing informative excitation trajectories.

\bibliographystyle{IEEEtran}
\bibliography{bibliography}

\end{document}